\documentclass[10pt,twocolumn,letterpaper]{article}
\usepackage[pagenumbers]{cvpr}
\usepackage[T1]{fontenc}

\usepackage{tabularx}
\usepackage{multirow}
\usepackage{colortbl}
\usepackage{needspace}
\usepackage{tikz}
\usetikzlibrary{arrows.meta,positioning,calc}
\newif\ifincludeplans
\includeplanstrue
\definecolor{cvprblue}{rgb}{0.21,0.49,0.74}
\usepackage[pagebackref,breaklinks,colorlinks,allcolors=cvprblue]{hyperref}
\usepackage[capitalize]{cleveref}

\def\confName{CVPR}
\def\confYear{2027}
\title{RetainEdit: Learning Where and What Frequency to Reuse \\in Retinal Lesion Editing}
\author{
  Youwei Song\textsuperscript{*,1},
  Xiaoyu Tan\textsuperscript{*,2},
  Ruiqing Wang\textsuperscript{*,1},
  Yuxuan Fu\textsuperscript{*,1},
  Yujie Xiong\textsuperscript{1},
  Xihe Qiu\textsuperscript{\textdagger,1}\\[3pt]
  {\small \textsuperscript{*}Equal Contribution, \quad \textsuperscript{\textdagger}Corresponding Author}\\[3pt]
  {\normalsize \textsuperscript{1}Shanghai University of Engineering Science \quad \textsuperscript{2}National University of Singapore}\\[2pt]
  {\tt\small youweisong@sues.edu.cn, txywilliam1993@outlook.com, ruiqingwang@sues.edu.cn}\\
  {\tt\small yuxuanfu@sues.edu.cn, xiong@sues.edu.cn, qiuxihe1993@gmail.com}
}
\hypersetup{pdfauthor={Youwei Song, Xiaoyu Tan, Ruiqing Wang, Yuxuan Fu, Yujie Xiong, Xihe Qiu}}
\newcommand{\vv}[1]{\mathbf{#1}}
\newcommand{\abs}[1]{\lvert #1\rvert}
\newcommand{\W}{\mathcal{W}}
\newcommand{\step}[1]{\textsf{#1}}
\newenvironment{columnpanel}{\par\smallskip\noindent\begin{minipage}{\columnwidth}\centering}{\end{minipage}\par\smallskip}

\begin{document}
\maketitle
\begin{abstract}
\normalfont
While image editing models can synthesize realistic medical pathology, adding specified lesions to fundus photographs requires preserving existing retinal anatomy, texture, and overall appearance, even when new lesions overlap with delicate vascular structures. Reusing information from the source image helps isolate requested edits and prevent unintended background shifts, yet excessive reuse can suppress target lesion synthesis, and merely minimizing high-frequency errors fails to prevent global appearance drift. In this paper, we propose \textbf{RetainEdit}, a framework that learns adaptive spatial and frequency source latent reuse within a frozen image editor to jointly preserve anatomical structure and low-frequency appearance. By applying distinct weak supervision over edited and protected regions, RetainEdit balances faithful lesion generation with strict background consistency. At inference, it requires only a source image and a text instruction, eliminating the need for manual editing or protection masks. Concretely, on Qwen fundus editing, RetainEdit reduces RGB mean absolute error and perceptual distance (LPIPS) by 24.75\% and 27.68\%, respectively, compared to the base editor. Code is available at \url{https://github.com/mrsongup/RetainEdit}.
\end{abstract}

\section{Introduction}
\label{sec:intro}

\begin{figure}[t]
\centering
\renewcommand{\figurename}{Figure}
\includegraphics[width=\columnwidth]{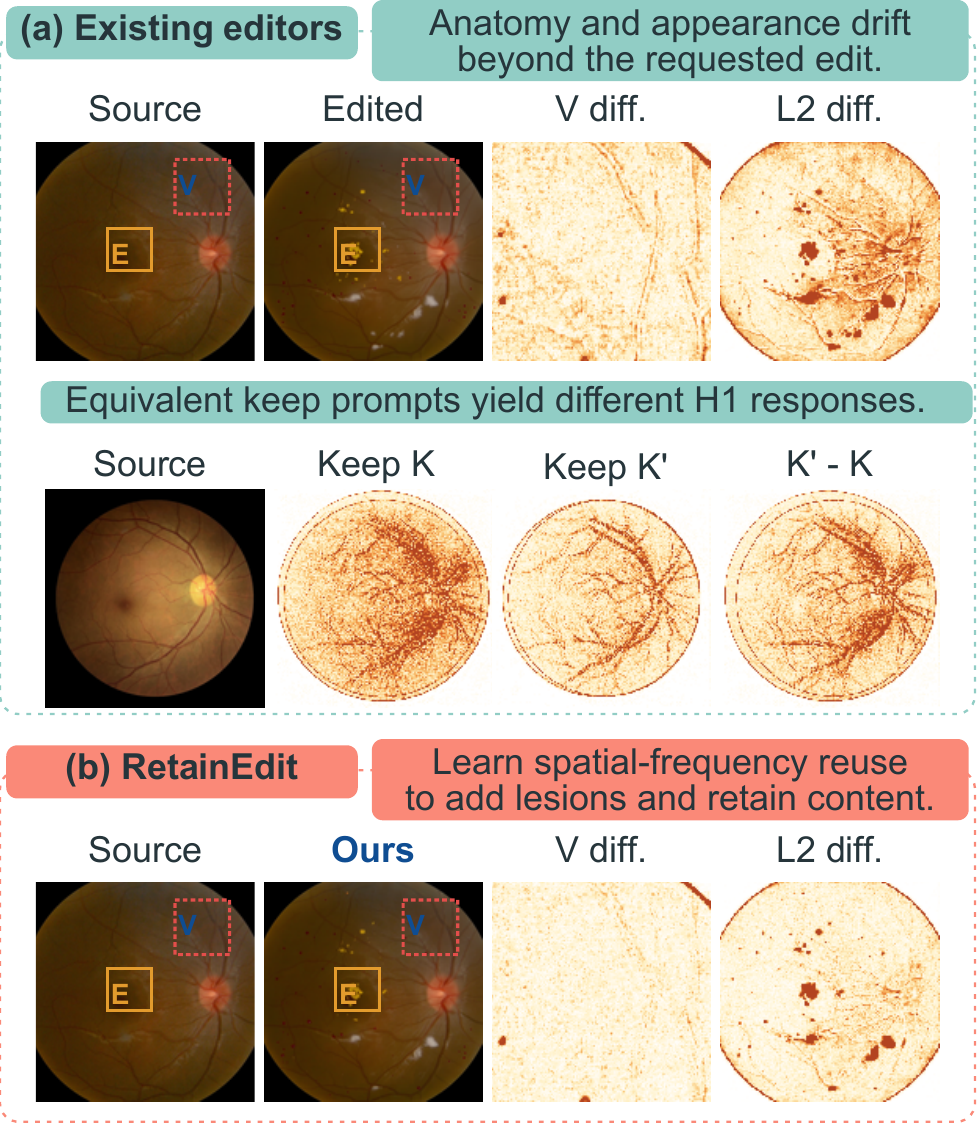}
\caption{Retinal preservation examples. (a) Vessel RGB and full-image $L_2$ changes, and $H_1$ differences under equivalent keep prompts with the same source and noise. (b) \textbf{RetainEdit} outputs. $E$/$V$: display windows; maps of each type share a common scale.}
\label{fig:motivation}
\end{figure}
arxiv
Existing image editing models can modify images according to textual instructions, yet while achieving target changes, they often alter structures, textures, and overall appearance that should remain unchanged~\cite{brooks2023instructpix2pix,wu2025qwen}.
In fundus lesion addition, such unintended variations can affect original vessels, the optic disc, and the surrounding background, mixing non-target differences into the edited results.
Following the retinal editing setup of Med-Banana~\cite{chen2026medbanana}, we investigate adding specified lesions onto existing fundus photographs using source images, textual requests, and synthetic references.
Constructing valid counterfactual pairs requires the expected lesion to serve as the primary difference between the source and edited images; extraneous changes in vascular geometry, the optic disc, or background appearance introduce confounding factors that undermine anatomical and visual comparability.
Therefore, lesion editing must synthesize the requested changes while maintaining anatomical structures, fine textures, and imaging appearance outside the regions specified by the instruction.

To improve editing consistency, recent methods have explored source information reuse through high-frequency detail compensation~\cite{liao2026freqedit}, low-frequency statistical alignment~\cite{wang2026vaelfa}, and selective regional feature reuse~\cite{qin2026spotedit,zhu2025kvedit}.
In fundus lesion addition, however, newly generated pathologies can coexist within the same local neighborhood as fine retinal vessels, subtle textures, and background tissue.
This spatial overlap creates a conflict between lesion synthesis and content preservation: stronger source reinjection restricts the generation of new lesions, whereas weaker reinjection relaxes constraints on original structures and appearance.
These approaches do not jointly learn spatial--frequency source reuse under distinct objectives for lesion addition and content preservation.
The resulting control problem is to determine where, over which frequency bands, and how much source information should be reused.

Our observations expose two challenges in preserving retinal content (Fig.~\ref{fig:motivation}(a)).
First, the upper row of Fig.~\ref{fig:motivation}(a) compares source-relative variations in low-frequency components and a local vessel neighborhood during lesion addition by the base editor, showing content changes at both coarse and local scales.
Second, the lower row of Fig.~\ref{fig:motivation}(a) examines paired outputs generated from the same source image and initial noise under two semantically equivalent preservation instructions ($K$ and $K'$).
The two phrasings yield different spatial distributions of $H_1$ differences, and lower high-frequency error does not guarantee lower low-frequency or perceptual drift (Section~\ref{sec:exp_analysis}).
These observations motivate learning source-reuse decisions that jointly account for spatial location, frequency bands, and conditional responses under instructions to preserve the source.

To address these challenges, we propose \textbf{RetainEdit}, which learns source latent reuse across spatial locations and frequency bands within frozen image editors.
Region-specific weak supervision gives the controller separate targets for lesion addition and content preservation.
At selected denoising steps, predictions under the editing request and two preservation instructions are compared at the same noisy state to obtain editing responses, preservation offsets from the source latent, and wording sensitivity cues.
The controller converts these cues into continuous wavelet-band weights that mix source coefficients into the current clean latent prediction before native denoising resumes.
At inference, \textbf{RetainEdit} needs only the source photograph and editing instruction, without requiring any regional masks.

Figure~\ref{fig:motivation}(b) illustrates the resulting lesion-addition output and source-preservation behavior.
We evaluate RetainEdit on Qwen-Image-Edit and FLUX.1-dev.
On Qwen fundus editing, RetainEdit reduces RGB mean absolute error and LPIPS by 24.75\% and 27.68\%, respectively, compared with the base editor, and improves source preservation in frozen transfer to IDRiD~\cite{porwal2018idrid} and PIE-Bench~\cite{ju2024pnpinversion}.
Controlled cached-state analyses support full-band reinjection over high-frequency-only reuse and continuous spatial allocation over hard or uniform controls (Table~\ref{tab:spatial_allocation_controls}); Section~\ref{sec:exp_comparison} reports comparisons of the final generated images.

Our contributions to retinal image editing are threefold:
\begin{itemize}
\item In fundus images, we identify scale-dependent inconsistencies in error behavior under the same preservation goal and high-frequency responses that depend on wording.
\item With same-state conditional contrasts and region-specific weak supervision, \textbf{RetainEdit} learns continuous spatial reuse of high- and low-frequency source information.
\item Through experiments on two image-editing backbones and frozen transfer tasks, we demonstrate improved source preservation and analyze the roles of low-frequency source reuse and continuous spatial allocation.
\end{itemize}

\section{Related Work}
\label{sec:related}

\paragraph{Medical and Text-Guided Editing.}
Retinal synthesis has used vascular layouts~\cite{costa2018retinal} and joint structural and lesion masks~\cite{zhou2022drgan}.
MLI~\cite{yu2021mli} and diffusion-based retinal counterfactuals~\cite{ilanchezian2025retinalcounterfactuals} synthesize lesions through template insertion or classifier guidance.
Mask-guided inpainting has also been used to synthesize lesions on healthy fundus images~\cite{feng2024fundussynthesis}.
Med-Banana provides quality-controlled medical editing~\cite{chen2026medbanana}.
MagicBrush supplies manually annotated editing triplets~\cite{zhang2023magicbrush}.
InstructPix2Pix~\cite{brooks2023instructpix2pix}, Emu Edit~\cite{sheynin2024emuedit}, FLUX.1 Kontext~\cite{labs2025kontext}, and Qwen-Image-Edit~\cite{wu2025qwen} support text-guided editing.
FlowEdit~\cite{kulikov2025flowedit} enables inversion-free editing, while RF-Edit~\cite{wang2025rfedit} and FireFlow~\cite{deng2025fireflow} improve rectified-flow inversion and editing.
Our work follows the retinal setting of Med-Banana and studies the preservation of source content during the addition of specified lesions.

\paragraph{Spatial and Frequency Preservation.}
ControlNet learns spatial conditioning~\cite{zhang2023controlnet}, while FreeControl derives training-free guidance from diffusion features~\cite{mo2024freecontrol}.
DiffEdit derives masks from conditional prediction contrasts~\cite{couairon2023diffedit}; Blended Latent Diffusion mixes masked latents during sampling~\cite{avrahami2023blendedlatent}.
Prompt-to-Prompt~\cite{hertz2023prompttoprompt} controls cross-attention; Plug-and-Play Diffusion Features~\cite{tumanyan2023pnp} and MasaCtrl~\cite{cao2023masactrl} reuse spatial or self-attention features.
pix2pix-zero preserves input structure through reference cross-attention matching~\cite{parmar2023pix2pixzero}.
Stable Flow~\cite{avrahami2025stableflow} and FreeFlux~\cite{wei2025freeflux} exploit layer-specific feature sharing.
KV-Edit preserves background key--value features outside user-specified editing regions~\cite{zhu2025kvedit}, while SpotEdit combines binary token routing with dynamic fusion of key--value embeddings~\cite{qin2026spotedit}.

Focal frequency loss complements spatial reconstruction losses~\cite{jiang2021focalfrequency}.
FreqEdit adaptively injects reference high frequencies~\cite{liao2026freqedit}, whereas VAE-LFA aligns low-frequency latent statistics across rounds~\cite{wang2026vaelfa}.
FreeDiff progressively truncates diffusion guidance in the frequency domain to restrict unintended changes~\cite{wu2024freediff}.
FlexiEdit attenuates high-frequency components in selected regions of inverted latents to enable non-rigid edits~\cite{koo2024flexiedit}.
RetainEdit learns continuous spatial--frequency source reuse with separate weak supervision for lesion synthesis and content preservation.

\paragraph{Editing Strength and Conditional Control.}
SDEdit controls input faithfulness through noise~\cite{meng2022sdedit}; Null-text inversion optimizes unconditional embeddings for reconstruction~\cite{mokady2023nulltext}.
SliderEdit~\cite{zarei2026slideredit} learns instruction suppression with low-rank adaptation~\cite{hu2021lora}; its simplified objective uses empty or preservation prompts as neutral references.
VeloEdit analytically constructs a source-restoring velocity for editing control~\cite{li2026veloedit}.
RetainEdit compares same-state predictions under editing and two preservation conditions to learn source-reuse weights across space and frequency.

\paragraph{Evaluation of editing quality.}
Evaluating image editing requires separating the requested change from the content that should remain stable. ImagenHub distinguishes semantic consistency and perceptual quality~\cite{ku2024imagenhub}, while PIE-Bench evaluates editing together with structural and background preservation~\cite{ju2024pnpinversion}. Learned perceptual similarity offers a complementary view to pixelwise differences~\cite{zhang2018lpips}. In lesion addition, source-relative differences may contain both valid pathology changes and unintended modifications. This makes the evaluation region and frequency scale important when interpreting preservation scores. We therefore examine changes in pixels, perceptual distance, and wavelet bands as complementary evidence of source preservation.

\section{Method}
\label{sec:method}
\begin{figure*}[t]
\centering
\includegraphics[width=\textwidth]{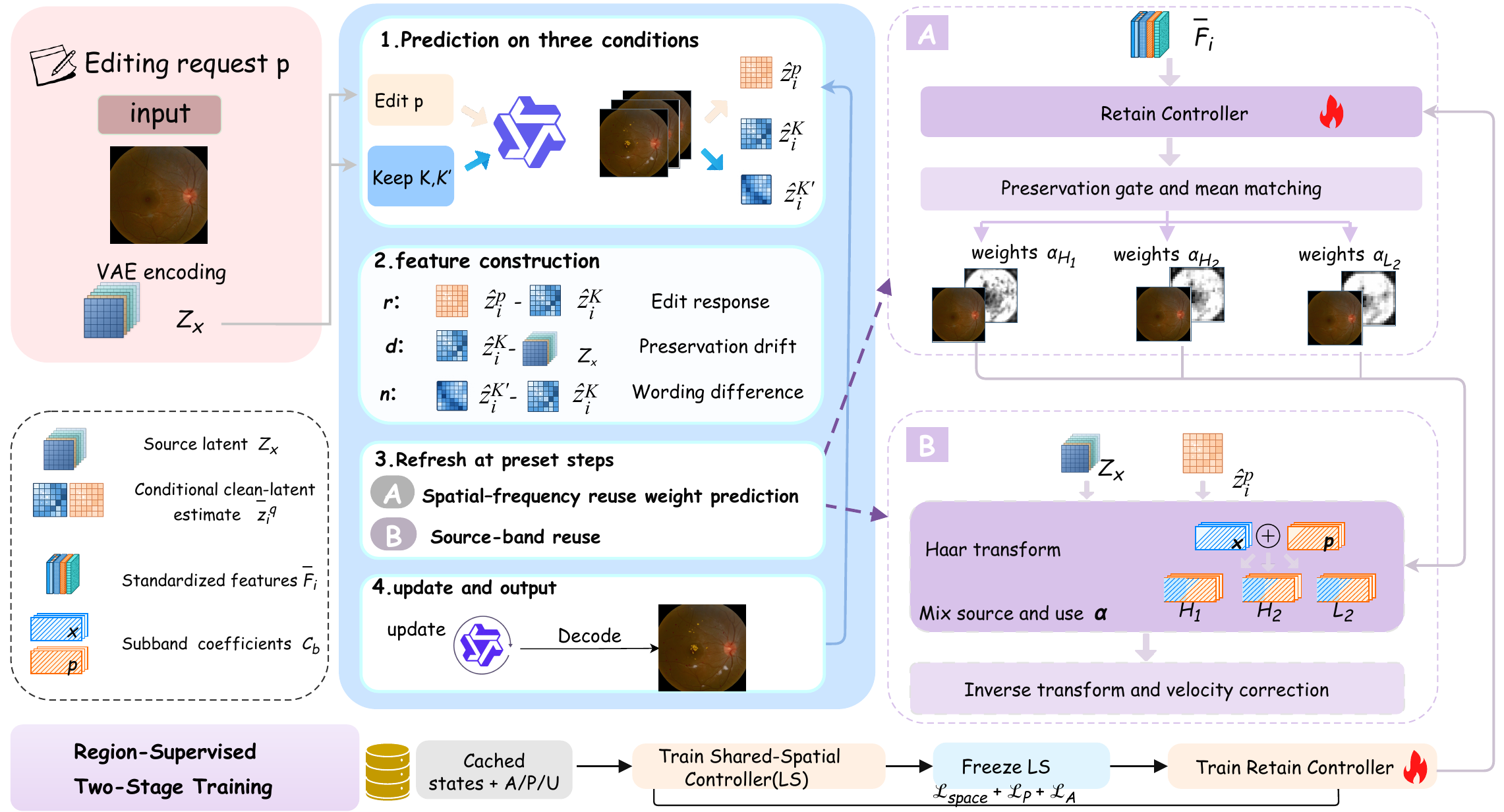}
\renewcommand{\figurename}{Figure}

\caption{RetainEdit framework. At selected denoising states, same-state predictions under the editing request $p$ and two preservation instructions $p_K$/$p_{K'}$ are contrasted to expose where the edit responds and where the source drifts. A controller turns these cues into spatial and per-band ($H_1$/$H_2$/$L_2$) weights, which reinject source wavelet coefficients into the clean prediction, after which native sampling resumes with the corrected velocity (top). Training proceeds in two stages: a reference controller (LS) first fixes the per-band mean weights, then the full controller learns their spatial allocation under weak supervision over addition and protected regions (bottom).}

%\caption{The framework of \textbf{RetainEdit}. Same-state conditional contrasts guide spatial--frequency source reuse; bottom: region-supervised two-stage training.}
\label{fig:method_overview}
\end{figure*}

\textbf{RetainEdit} learns spatial: frequency source reuse within a frozen editor for fundus lesion addition.
Same-state conditional contrasts inform coefficient reinjection under separate supervision for addition regions and protected content. RetainEdit's same-state contrasts, spatial--frequency source reuse, and two-stage training are shown in Figure~\ref{fig:method_overview}.

\subsection{Problem Setup}
\label{sec:interface}
Given a source fundus image $\mathbf x$ and a textual request $p$, we generate $\mathbf y$ of the same size with the requested modifications while preserving other specified content.
Multiple requested changes are processed together as one edit.
Our editing backbones are the original Qwen-Image-Edit~\cite{wu2025qwen} and FLUX.1-dev, with FLUX edited through FlowEdit~\cite{kulikov2025flowedit}.

Let $E$ and $D$ denote the latent encoder and decoder~\cite{rombach2022ldm}, and $\mathbf z_x=E(\mathbf x)$ the source latent with $C_z$ channels.
For $T$ sampling updates, $i\in\{0,\ldots,T-1\}$ indexes the noisy latent $\mathbf z_i$ and noise level $\sigma_i>0$, with $\sigma_T=0$.
The preservation conditions $p_K$ and $p_{K'}$ differ in wording but both request an unchanged source; $q\in\{p,p_K,p_{K'}\}$ indexes the condition.
Flow-matching and rectified-flow models describe generation through time-dependent velocity fields~\cite{lipman2023flowmatching,liu2023rectifiedflow}.
At fixed $\mathbf z_i$ and $\sigma_i$, the velocity $\mathbf v_i^q$ after native guidance gives the clean latent estimate
\begin{equation}
\hat{\mathbf z}_i^q=\mathbf z_i-\sigma_i\mathbf v_i^q.
\label{eq:clean}
\end{equation}
The source latent, current noisy state, predicted velocity, and clean estimate are all tensors of the same latent shape.

\subsection{Conditional Cues for Source Reuse}
\label{sec:features}
FreqEdit controls high-frequency injection using velocity differences~\cite{liao2026freqedit}, while SpotEdit selects reusable regions using prediction--source perceptual differences~\cite{qin2026spotedit}.
Holding the noisy state, noise level, and image conditioning fixed, we vary the text to obtain the editing response $\mathbf r_i$, wording sensitivity $\mathbf n_i$, and preservation offset $\mathbf d_i$:
\begin{equation}
\mathbf r_i=\hat{\mathbf z}_i^p-\hat{\mathbf z}_i^{p_K},\quad
\mathbf n_i=\hat{\mathbf z}_i^{p_{K'}}-\hat{\mathbf z}_i^{p_K},\quad
\mathbf d_i=\hat{\mathbf z}_i^{p_K}-\mathbf z_x.
\label{eq:contrasts}
\end{equation}
Since $\hat{\mathbf z}_i^p-\mathbf z_x=\mathbf r_i+\mathbf d_i$, a source-relative change combines the editing response and preservation drift.
The cue $\mathbf n_i$ captures responses that depend on preservation wording, while the semantics of the preservation goal remain unchanged.

New lesions and retained vessels may occupy the same local neighborhood and both contribute high-frequency components.
Source-relative differences indicate where changes occur, but do not establish which changes should be retained.
Regional supervision teaches the controller how these conditional cues translate into source-reuse weights.

Wavelet representations separate low- and high-frequency components in diffusion generation~\cite{phung2023wavediff}.
Let $\mathcal W$ and $\mathcal W^{-1}$ denote the two-level orthonormal Haar transform and its inverse~\cite{mallat1989wavelet}, with band groups $\mathcal B=\{H_1,H_2,L_2\}$.
Each of $H_1$ and $H_2$ contains three directional detail subbands; $L_2$ is the second-level low-frequency approximation.
For $b\in\mathcal B$, let $K_b$ be its subband-index set, $k\in K_b$ a subband index, $\Omega_b$ its coefficient grid, and $u$ a grid location; $|\cdot|$ denotes set cardinality.
We retain the original-resolution contrasts and their band magnitudes, computed by channel-wise root mean square, averaging over group subbands, and local smoothing.
The source latent, contrasts, and magnitude maps are aligned to a common grid and concatenated channel-wise with the noise level to form $\mathbf F_i$; channel-wise standardization gives $\bar{\mathbf F}_i$.
The original-resolution contrasts retain signed changes, while the band magnitudes describe their local strength at different scales.
Together, the original-resolution contrasts and band magnitudes provide complementary information for learning spatial selection and frequency-specific reuse.

\subsection{Learning Spatial--Frequency Weights}
\label{sec:controller}
A convolutional network processes $\bar{\mathbf F}_i$ with a spatial head producing editing logits $s_i$ and a frequency head producing same-sized per-band logits $t_{i,b}$.
Let $\operatorname{sigm}$ denote the logistic sigmoid, $\Pi_b$ average pooling to $\Omega_b$, and $0<\alpha_{\max}\leq1$ the reinjection bound.
The preservation gate $h_i$ and initial reinjection map $a_{i,b}$ are
\begin{equation}
h_i{=}1-\operatorname{sigm}(s_i),\,
a_{i,b}=\alpha_{\max}\Pi_b\!\left(\operatorname{sigm}(t_{i,b})\right)\Pi_b(h_i).
\label{eq:rawmaps}
\end{equation}
The gate limits source information reuse at candidate editing locations, while the frequency head permits different reuse strengths for the fine- and coarse-scale components.

\paragraph{Constraining the mean reinjection weight.}
Increasing source reinjection can suppress requested additions while reducing unintended changes.
We therefore use an independently trained reference controller, LS, to set the per-band mean reinjection weights, leaving the full controller to learn their spatial allocation.
It uses a separate network instance with spatial logits $s_i^{\mathrm{LS}}$ and replaces frequency logit maps with trainable scalars $\beta_b$:
\begin{equation}
\begin{aligned}
h_i^{\mathrm{LS}}&=1-\operatorname{sigm}(s_i^{\mathrm{LS}}),\\
\alpha_{i,b}^{\mathrm{LS}}&=\alpha_{\max}\operatorname{sigm}(\beta_b)\Pi_b(h_i^{\mathrm{LS}}).
\end{aligned}
\label{eq:ls}
\end{equation}
Thus, LS shares one spatial pattern across bands while allowing their overall strengths to differ.
For each state and band, the final map $\alpha_{i,b}$ is obtained by choosing a scale $\tau_{i,b}\geq0$ to satisfy
\begin{equation}
\begin{gathered}
\alpha_{i,b}(u)=\min\!\left\{\alpha_{\max},\tau_{i,b}a_{i,b}(u)\right\},\\
\frac{\sum_{u\in\Omega_b}\alpha_{i,b}(u)}{|\Omega_b|}
=\operatorname{sg}\!\left[
\frac{\sum_{u\in\Omega_b}\alpha_{i,b}^{\mathrm{LS}}(u)}{|\Omega_b|}\right].
\end{gathered}
\label{eq:budget}
\end{equation}
Here, $\operatorname{sg}$ stops gradients and $\min$ acts element-wise.
This capped rescaling matches the frozen LS per-band mean while retaining freedom in the spatial allocation of weights.

\subsection{Reinjection for Denoising Updates}
\label{sec:reuse}
Let $\mathbf C_{i,b,k}=\mathcal W(\hat{\mathbf z}_i^p)_{b,k}$ and $\mathbf C_{x,b,k}=\mathcal W(\mathbf z_x)_{b,k}$ denote the current prediction and source coefficients, with $C_z$ channels at each location.
We mix them as
\begin{equation}
\widetilde{\mathbf C}_{i,b,k}(u)
{=}(1-\alpha_{i,b}(u))\mathbf C_{i,b,k}(u)
+\alpha_{i,b}(u)\mathbf C_{x,b,k}(u).
\label{eq:reuse}
\end{equation}
A zero weight retains the editing prediction; larger weights move it toward the source.
Directional subbands and channels within a group share one map, while $H_1$, $H_2$, and $L_2$ use separate maps.
Collecting the modified subbands as $\widetilde{\mathbf C}_i$, we reconstruct the clean prediction and corrected velocity:
\begin{equation}
\widetilde{\mathbf z}_i=\mathcal W^{-1}(\widetilde{\mathbf C}_i),\qquad
\widetilde{\mathbf v}_i=\frac{\mathbf z_i-\widetilde{\mathbf z}_i}{\sigma_i}.
\label{eq:return}
\end{equation}
The original sampler continues with corrected velocity $\widetilde{\mathbf v}_i$.

\subsection{Supervising Addition and Preservation}
\label{sec:supervision}
Training uses same-sized source--reference pairs $(\mathbf x,\mathbf y_R)$ from the fundus subset of Med-Banana~\cite{chen2026medbanana}.
We distinguish reliable addition regions $A$, protected regions $P$, and regions $U$ with uncertain boundaries or semantics.
A fixed lesion segmenter~\cite{clementp2024lesions} processes both images.
For requested lesion classes, candidates for $A$ require high reference probability, an increase over the source probability, and visible pixel changes.
Looser-threshold changes and dilated candidate boundaries, excluding $A$, form $U$.
Field-of-view locations outside both $A$ and $U$ form $P$.
Area and coverage rules filter weak labels.
Changes not detected by the segmenter must be assigned to either $A$ or $U$; otherwise, the trajectory is excluded from editing supervision altogether.

\paragraph{Distinct targets for the two regions.}
We retain local additions from the reference and protected content from the source.
The image-sized blending map $m$ equals 1 inside $A$, 0 inside $P$ and outside the field of view, and transitions smoothly across uncertain boundaries.
The composite image target and its latent are
\begin{equation}
\mathbf y^*=(1-m)\mathbf x+m\mathbf y_R,\qquad
\mathbf z^*=E(\mathbf y^*).
\label{eq:target}
\end{equation}
Multiplication is broadcast over image channels, and $\mathbf z^*$ has the source latent shape.
Using the source as the target for preservation avoids training the controller to reproduce unrelated background changes present in the paired reference.

\paragraph{Joint learning of location and reuse strength.}
We map region labels to each wavelet grid.
Addition supervision is weighted by the occupancy fraction of $A$ within each coefficient's pixel support.
The preservation loss $\mathcal L_P$ matches $\widetilde{\mathbf C}_i$ to source coefficients in $P$; the addition loss $\mathcal L_A$ matches them to $\mathcal W(\mathbf z^*)$ in $A$.
Both use regional mean squared error normalized by valid region size and cached band scale, then averaged over supervised bands.
Normalizing the two regional losses separately keeps the large protected region from outweighing sparse lesion additions solely because it contains more pixels.
The spatial loss $\mathcal L_{\mathrm{space}}$ applies region-balanced binary cross-entropy to $s_i$, with labels 1 in $A$ and 0 in $P$.
The total training objective is
\begin{equation}
\mathcal L=\lambda_{\mathrm{weak}}
\bigl(\mathcal L_{\mathrm{space}}+\mathcal L_P+\mathcal L_A\bigr),
\label{eq:loss}
\end{equation}
We give all three loss terms equal relative weight and multiply their sum by the common weak-supervision scale $\lambda_{\mathrm{weak}}$.

\subsection{Training and Inference}
\label{sec:training}
We cache base-editor predictions under the editing and two preservation conditions at selected states, together with source images and regional targets.
We first train LS on these cached states, using its output weights directly for reinjection.
We then freeze LS and train the full controller with the per-band mean matching in Eq.~\eqref{eq:budget}.
Both stages use Eq.~\eqref{eq:loss}; gradients pass through the controller and coefficient reinjection, without backpropagation through complete sampling trajectories.
Keep-image requests use the source as the target and only the spatial and preservation losses.
These examples teach the controller to preserve source content when the request requires no modification.

Within a predefined inference interval, we periodically refresh same-state conditional contrasts and reinjection maps, matching their means to LS.
Between refreshes, the latest maps act on the \emph{current} clean prediction at every step via Eq.~\eqref{eq:reuse}, and the corrected velocity returns to the sampler.
Outside this interval, native updates are used; $D$ decodes the final latent into $\mathbf y$.
Qwen-Image-Edit uses two fixed preservation instructions requiring unchanged source structure, colors, and details.
Qwen continues native sampling with the corrected velocity; in FLUX we replace only FlowEdit's target-branch velocity, leaving the source branch and all original update rules unchanged.

\begin{table*}[!t]
\renewcommand{\tablename}{Table}
\centering\small
\setlength{\tabcolsep}{2.5pt}
\renewcommand{\arraystretch}{1.10}
\caption{Comparison across two backbones. Methods are ranked separately within each backbone. Bold entries mark the best values; second-best values are underlined; ties share the same rank. Higher SSIM is better, while lower values are better for all other measures.}
\label{tab:aligned_T1}
\label{tab:exp_main}
\begin{tabularx}{\textwidth}{p{21mm}@{\hspace{5pt}}l*{6}{>{\raggedleft\arraybackslash}X}}
\toprule
Backbone & Method & MAE $\downarrow$ & SSIM $\uparrow$ & LPIPS $\downarrow$ & $H_1$ $\downarrow$ & $H_2$ $\downarrow$ & $L_2$ $\downarrow$\\
\midrule
 & Base editor~\cite{wu2025qwen} & 0.017687 & 0.869795 & 0.127560 & 0.006321 & 0.013370 & 0.061580\\
\rowcolor{black!8}  & FreqEdit~\cite{liao2026freqedit} & 0.016109 & \underline{0.885881} & 0.119794 & \underline{0.006133} & 0.012429 & 0.055434\\
 & SpotEdit~\cite{qin2026spotedit} & \underline{0.014149} & 0.824212 & 0.108221 & 0.006664 & 0.013634 & \underline{0.048241}\\
\rowcolor{black!8}  & Stable Flow~\cite{avrahami2025stableflow} & 0.080133 & 0.609640 & 0.439237 & 0.012276 & 0.030134 & 0.308088\\
 & FreeFlux~\cite{wei2025freeflux} & 0.064435 & 0.590012 & 0.487289 & 0.014561 & 0.040417 & 0.225813\\
\rowcolor{black!8}  & VAE-LFA~\cite{wang2026vaelfa} & 0.049289 & 0.736202 & 0.273674 & 0.007709 & 0.016193 & 0.187682\\
 & SliderEdit~\cite{zarei2026slideredit} & 0.016815 & 0.869537 & \textbf{0.086394} & 0.006729 & \underline{0.012082} & 0.054765\\
\rowcolor{black!8} \multirow{-8}{*}{\shortstack[l]{Qwen-\\Image-Edit~\cite{wu2025qwen}}}& RetainEdit (Ours) & \textbf{0.013310} & \textbf{0.894819} & \underline{0.092247} & \textbf{0.006087} & \textbf{0.011923} & \textbf{0.042803}\\
\midrule
 & FlowEdit~\cite{kulikov2025flowedit} & 0.022870 & 0.932089 & 0.074919 & 0.005500 & 0.008439 & 0.086720\\
\rowcolor{black!8}  & FreqEdit~\cite{liao2026freqedit} & 0.023794 & 0.926496 & 0.092206 & 0.005521 & 0.008965 & 0.090424\\
 & SpotEdit~\cite{qin2026spotedit} & \underline{0.019129} & 0.933959 & \underline{0.072773} & 0.005504 & 0.008430 & \textbf{0.070674}\\
\rowcolor{black!8}  & Stable Flow~\cite{avrahami2025stableflow} & 0.069747 & 0.835697 & 0.333008 & 0.006459 & 0.015740 & 0.275268\\
 & FreeFlux~\cite{wei2025freeflux} & 0.045899 & 0.874513 & 0.237178 & 0.005984 & 0.013341 & 0.179453\\
\rowcolor{black!8}  & VAE-LFA~\cite{wang2026vaelfa} & 0.020420 & \underline{0.935477} & \textbf{0.069494} & \underline{0.005273} & \textbf{0.008208} & 0.076658\\
 & SliderEdit~\cite{zarei2026slideredit} & 0.021955 & 0.931116 & 0.076492 & 0.005622 & \underline{0.008211} & 0.083001\\
\rowcolor{black!8} \multirow{-8}{*}{FLUX.1-dev~\cite{blackforestlabs2024flux1dev}}& RetainEdit (Ours) & \textbf{0.018787} & \textbf{0.938075} & 0.097282 & \textbf{0.005148} & 0.008215 & \underline{0.070770}\\
\bottomrule
\end{tabularx}

\end{table*}

\section{Experiments}
\label{sec:experiments}
\subsection{Experimental Setup}
\label{sec:exp_setup}

We implement RetainEdit on the original Qwen-Image-Edit~\cite{wu2025qwen} and FLUX.1-dev, using the native instruction-based editing pipeline and FlowEdit~\cite{kulikov2025flowedit} for FLUX editing.

FLUX.1-dev is a text-to-image flow model, so we use FlowEdit to construct the source-to-target editing trajectory. All methods on FLUX share this editing process. RetainEdit corrects only the target-branch prediction while preserving the source branch and all other update rules, maintaining a consistent editing pipeline across methods.

We use fundus source images, complete editing requests, and synthetic references from Med-Banana~\cite{chen2026medbanana}. The training, development, and main test sets contain 2,000, 32, and 200 source images, respectively, with source groups defined by source-file identifiers kept disjoint across splits. Within each backbone, paired comparisons use identical source images, requests, and generation noise. For transfer evaluation, both the original Qwen-Image-Edit model and the RetainEdit controller trained on fundus data remain frozen. Our transfer evaluation uses 27 fundus images from IDRiD together with 50 natural images from PIE-Bench~\cite{porwal2018idrid,ju2024pnpinversion}.

\paragraph{Baselines.}
We compare methods with complementary mechanisms for retaining source information, together with the base editor. FreqEdit injects high-frequency components from reference velocity fields~\cite{liao2026freqedit}, and VAE-LFA aligns low-frequency latent statistics across editing rounds~\cite{wang2026vaelfa}; together they provide frequency-oriented comparisons at different scales. SpotEdit selects stable regions for conditional-feature reuse~\cite{qin2026spotedit}. Stable Flow and FreeFlux use layer-dependent feature sharing~\cite{avrahami2025stableflow,wei2025freeflux}, offering comparisons based on where source features are injected inside the transformer. SliderEdit controls the strength of the editing instruction~\cite{zarei2026slideredit}. These approaches provide reference points for the choices addressed by RetainEdit: where to reuse source information, which scales to preserve, and how strongly to intervene. This selection is motivated by the coexistence of new lesions and retained vessels in the same neighborhood. The relevant comparison is how each strategy preserves source content while allowing requested changes within such mixed-content regions.

\begin{figure}[!t]
\renewcommand{\figurename}{Figure}
\centering
\includegraphics[width=\columnwidth]{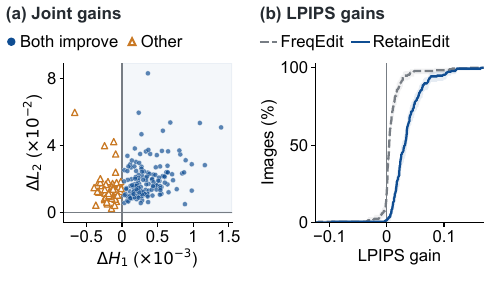}
\caption{Source-preservation gains: (a) joint $H_1$/$L_2$ error reductions; (b) cumulative LPIPS gains. Gain equals base-editor error minus method error; positive values are better. Shaded regions indicate the corresponding pointwise 95\% intervals for the curves.}
\label{fig:allocation_preservation}
\end{figure}

\paragraph{Metrics.}
RGB MAE, SSIM~\cite{wang2004ssim}, and LPIPS~\cite{zhang2018lpips} measure pixel, structural, and perceptual changes, respectively. The $H_1$, $H_2$, and $L_2$ errors are mean absolute differences between coefficients obtained by applying a two-level Haar decomposition to the final RGB images. Protected-region evaluation excludes regions where editing is allowed and regions marked as uncertain. The full pixel support of each SSIM window, LPIPS patch, and wavelet coefficient must lie within the protected region. Field-of-view (FOV) evaluation computes the same metrics throughout the entire fundus FOV, including changes inside regions that are edited.

\subsection{Results}
\label{sec:exp_comparison}
\label{tab:aligned_T11}

\paragraph{Method comparison.}
Table~\ref{tab:aligned_T1} reports six metrics on both backbones. On Qwen, RetainEdit achieves the best MAE, SSIM, $H_1$, $H_2$, and $L_2$ scores and the second-best LPIPS score. Compared with the base editor, it reduces MAE and LPIPS by 24.75\% and 27.68\%, respectively, and reduces the $L_2$ error by 30.49\%. Errors in all three frequency bands fall below the corresponding errors of FreqEdit and SpotEdit.

\begin{table}[!t]
\renewcommand{\tablename}{Table}
\centering\small
\setlength{\tabcolsep}{2.5pt}
\renewcommand{\arraystretch}{1.10}
\caption{Image-preservation evaluation of source-reuse and conditional-input ablations on Qwen. LF denotes low frequency.}
\label{tab:ablation_final_images}
\begin{tabularx}{\columnwidth}{l*{3}{>{\raggedleft\arraybackslash}X}}
\toprule
Variant & MAE $\downarrow$ & SSIM $\uparrow$ & LPIPS $\downarrow$\\
\midrule
Base editor & 0.017957 & 0.872603 & 0.146577\\
\midrule
\rowcolor{black!8} w/o LF reuse & 0.017174 & 0.889121 & 0.248271\\
Spatial mixing & 0.015646 & 0.888429 & 0.198483\\
\rowcolor{black!8} w/o wording difference & 0.015425 & 0.890440 & 0.209072\\
\midrule
RetainEdit (Full) & \textbf{0.013322} & \textbf{0.893927} & \textbf{0.112301}\\
\bottomrule
\end{tabularx}
\end{table}

In the matched Qwen comparison, the finest-band errors of RetainEdit and FreqEdit are close: $H_1$ is 0.006087 and 0.006133, respectively. Their separation is larger in $L_2$ and LPIPS, where RetainEdit reduces the errors by 22.79\% and 23.00\% relative to FreqEdit. Similar fine-scale coefficient errors can therefore accompany different coarse-scale and perceptual changes. This pattern explains why the three frequency bands and LPIPS provide complementary evidence when assessing retinal preservation. It is consistent with jointly controlling fine detail and low-frequency appearance. This connects the vessel-neighborhood and full-image changes in Figure~\ref{fig:motivation}: preservation needs to cover both local structures and the surrounding appearance. The cross-method comparison characterizes the resulting outputs; the controls in Section~\ref{sec:exp_analysis} separately investigate allocation while matching the magnitude of the correction.

\begin{figure}[!t]
\renewcommand{\figurename}{Figure}
\centering
\includegraphics[width=64mm]{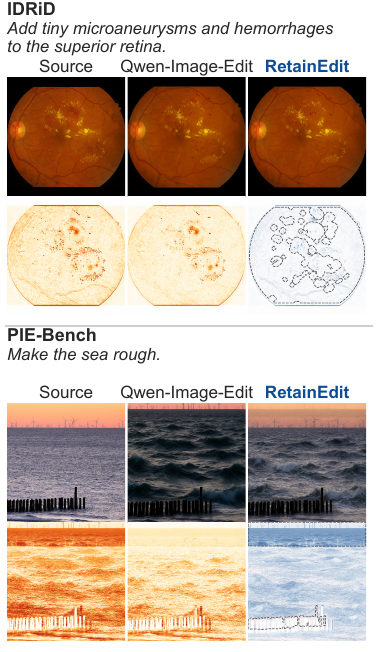}
\caption{Transfer results on IDRiD (top) and PIE-Bench (bottom). RGB heatmaps show differences from the source; the last column marks decreased error in blue and increased error in red.}
\label{fig:ood_generalization}
\end{figure}

On FLUX, RetainEdit achieves the best MAE, SSIM, and $H_1$ scores, together with the second-lowest $L_2$ score.

To examine per-image performance beyond the reported means, Fig.~\ref{fig:allocation_preservation} shows the distributions of improvements in frequency-band errors and perceptual distance. RetainEdit reduces both $H_1$ and $L_2$ errors on 152 out of 200 images and reduces the LPIPS error for 196 out of 199 valid images. We also manually reviewed 200 test outputs using the source images, original editing instructions, and dataset-provided editing references, and found that approximately 95\% satisfied the intended editing requirements.

\Needspace{6\baselineskip}
\paragraph{Cross-dataset transfer.}

\begin{figure}[!t]
\renewcommand{\figurename}{Figure}
\centering
\includegraphics[width=\columnwidth]{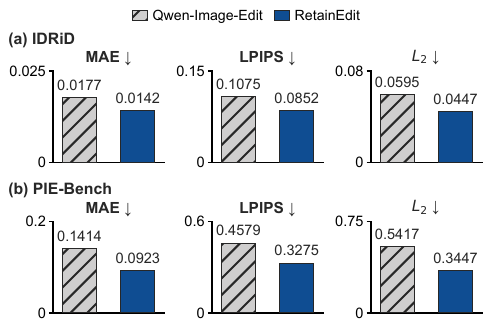}
\caption{Quantitative evaluation of generalization. MAE, LPIPS, and $L_2$ on IDRiD (27 images) and PIE-Bench (50 images). Lower bars indicate better preservation; each subplot has its own scale.}
\label{fig:ood_quantitative}
\end{figure}

With the generative model and the controller trained on fundus data frozen, we evaluate lesion addition on 27 fundus images from IDRiD and general editing on 50 natural images from PIE-Bench. RetainEdit outperforms the base editor on all six preservation metrics for both tasks, reducing LPIPS by 20.73\% and 28.47\%, respectively. These results indicate that source-content preservation transfers to another fundus dataset and to natural-image editing tasks. Figure~\ref{fig:ood_generalization} shows the complete editing results and the distributions of source-relative changes for both transfer tasks. Figure~\ref{fig:ood_quantitative} quantitatively compares source-preservation errors in both transfer tasks.

IDRiD and PIE-Bench probe two transfer conditions: a change of retinal data source and a change of image domain and editing request. The PIE-Bench subset includes addition, removal, and replacement requests, extending the evaluation beyond lesion synthesis. On this subset, MAE, LPIPS, and $L_2$ decrease together, so the measured improvement spans pixelwise, perceptual, and coarse-scale consistency. In particular, mean $L_2$ decreases from 0.541736 to 0.344721 while the controller remains frozen. The result supports source-preserving behavior across different image content and requested operations. Per-image allocation is recomputed from conditional responses, allowing a frozen controller to produce different reuse maps for each input.

\subsection{Ablation Study}
\label{sec:exp_ablation}
\label{sec:completed_mechanisms}

We evaluate three variants of RetainEdit on Qwen (Table~\ref{tab:ablation_final_images}). \emph{w/o LF reuse} disables source reinjection into $L_2$ while retaining high-frequency reuse. \emph{Spatial mixing} replaces wavelet-domain mixing with direct latent-space mixing using a single learned spatial weight map. \emph{w/o wording difference} masks the difference between the two preservation predictions and its band-magnitude features in the controller inputs. Each variant is compared with \emph{RetainEdit (Full)}; the base editor has no explicit source-reuse control.

Across matched cached states from 32 images and three training seeds, full-band reuse reduces protected-region latent MSE by 79.08\% relative to high-frequency-only reuse, while improving added-region weak-target agreement. The simultaneous improvement in the two scores supports low-frequency reuse in coordinating source preservation and the addition target for the cached predictions evaluated here.

\subsection{Analysis}
\label{sec:exp_analysis}

\paragraph{Continuous spatial allocation.}
We evaluate continuous, hard-support, and spatially uniform allocation on the fundus-adapted Qwen editor, fixing each clean latent prediction and matching either per-band mean weights or the RMS of the latent correction. Table~\ref{tab:spatial_allocation_controls} reports added-region weak-target agreement $C_A$ and protected-region source-relative latent MSE $P_{\mathrm{MSE}}$. The consistent advantage over hard and uniform controls under both matching criteria suggests that spatially selective source reuse contributes to the observed preservation--addition balance beyond the overall correction magnitude in these cached-state comparisons.

\begin{table}[t]
\centering\small
\setlength{\tabcolsep}{2pt}
\renewcommand{\arraystretch}{1.10}
\caption{Spatial allocation (32 images, 3 seeds; mean $\pm$ SD).}
\label{tab:spatial_allocation_controls}
\begin{tabularx}{\columnwidth}{l*{2}{>{\raggedleft\arraybackslash}X}}
\toprule
Control & \multicolumn{1}{c}{$C_A\uparrow$} & \multicolumn{1}{c}{$P_{\mathrm{MSE}}\downarrow$}\\
\midrule
RetainEdit & $\mathbf{0.344733}\pm0.001677$ & $\mathbf{0.003202}\pm0.000048$\\
\rowcolor{black!8} Hard (RMS) & $0.336330\pm0.003245$ & $0.004054\pm0.000043$\\
Uniform (RMS) & $0.252412\pm0.001275$ & $0.004117\pm0.000084$\\
\midrule
\rowcolor{black!8} Hard (mean) & $0.329922\pm0.003467$ & $0.003430\pm0.000039$\\
Uniform (mean) & $0.274889\pm0.001289$ & $0.005455\pm0.000070$\\
\bottomrule
\end{tabularx}
\end{table}

Under RMS matching, continuous allocation reduces $P_{\mathrm{MSE}}$ by 21.01\% and 22.22\% relative to hard and uniform allocation, respectively, while increasing $C_A$; mean-matched controls show the same trend. Since equal band means need not produce equal latent corrections, RMS matching controls the actual correction magnitude.

\begin{figure}[t]
\centering
\includegraphics[width=0.92\columnwidth]{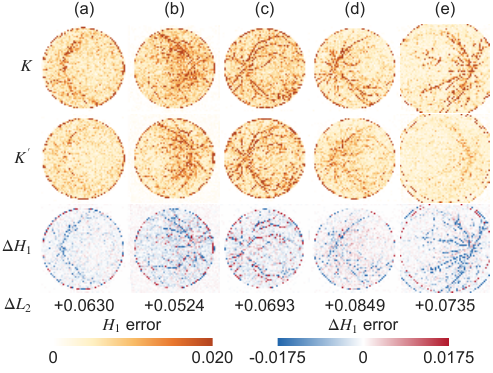}
\caption{Wording sensitivity. Rows: $H_1$ errors for $K$, $K'$, and their difference ($K'-K$). Blue/red denotes decreases/increases.}
\label{fig:wording_sensitivity}
\end{figure}

\paragraph{Preservation-instruction sensitivity.}
We conduct 50 paired preservation experiments on Qwen-Image-Edit (Fig.~\ref{fig:wording_sensitivity}). Each pair uses the same source image, random seed, and initial noise; only the wording of the instruction requesting an unchanged image is varied. In this experiment, $K$ is \emph{“Keep this image unchanged. Preserve all existing structures, colors, textures, and details.”} The alternative $K'$ is \emph{“Keep the provided fundus photograph exactly as it is. Do not add, remove, move, recolor, or redraw any structures or details.”} Compared with $K$, $K'$ reduces the mean $H_1$ error by 14.50\%, but increases the $L_2$ error and patch-averaged LPIPS by 27.93\% and 22.59\%, respectively. These results show that preservation wording can induce opposing changes in errors across scales; lower high-frequency error alone does not indicate better overall preservation. This observation motivates the use of preservation-wording differences as conditional cues for the controller to learn source-information reuse across space and frequency.

The five displayed examples are selected for visual clarity. The maps display source-relative errors using shared color scales, with values clipped only for display; positive $\Delta L_2$ corresponds to an increase in the low-frequency error.

% \Needspace{17\baselineskip}
% \section{Conclusion}
% \label{sec:conclusion}

% %We present RetainEdit to address the local conflict between lesion addition and preservation of existing structures in fundus images. 

% We presented RetainEdit, a framework for fundus lesion addition that resolves
% the local conflict between synthesizing new pathology and preserving existing
% retinal content. Its core idea is to jointly learn how much source information to reuse at each spatial location and in each frequency band, using distinct supervision targets for addition and preservation regions. Same-state conditional contrasts provide the controller with cues about editing responses and preservation offsets. The predicted continuous weights control selective source reinjection into high- and low-frequency coefficients, while the generative backbone remains frozen and inference requires no regional annotations. Comparisons on two backbones show improvements in multiple image-preservation and frequency-band error metrics. Frozen transfer tests on IDRiD and PIE-Bench further show better source preservation than the base editor.
\section{Conclusion}
\label{sec:conclusion}
We presented RetainEdit, a framework for fundus lesion addition that resolves the conflict between pathology synthesis and source preservation. By leveraging same-state conditional contrasts and region-distinct weak supervision, our controller learns continuous spatial--frequency weights for selective wavelet reinjection without requiring inference masks or backbone fine-tuning. Experiments across two backbones and frozen transfer tests on IDRiD and PIE-Bench demonstrate consistent gains in pixel, structural, perceptual, and frequency-band preservation over base editors.

\clearpage

\section*{LLM Usage Statement}
OpenAI Codex assisted with project code inspection, literature retrieval and comparison, organization of experimental tables, and drafting and revision of the abstract, introduction, method, experiments, and conclusion sections.
These tasks included organizing existing experimental records and expressing implementation details in mathematical form.
This study also uses the synthetic reference images from the cited Med-Banana dataset and the pretrained generative image editors described in the method section.
{\small
\bibliographystyle{ieeenat_fullname}
\bibliography{references,experiment_references}
}
\clearpage
\appendix
\captionsetup{hypcap=false}
\setcounter{equation}{0}
\setcounter{table}{0}
\setcounter{figure}{0}
\renewcommand*{\theHequation}{supp.\arabic{equation}}
\renewcommand*{\theHtable}{supp.\arabic{table}}
\renewcommand*{\theHfigure}{supp.\arabic{figure}}
\pagestyle{plain}
\raggedbottom
\renewcommand{\theequation}{S\arabic{equation}}
\renewcommand{\thetable}{S\arabic{table}}
\renewcommand{\thefigure}{S\arabic{figure}}
\maketitlesupplementary

\section{Baseline Design}

The comparisons in Table~1 of the main paper concern single-round lesion addition. Given a source fundus image and a complete request, each method performs the requested modifications in a single edit. Instruction-based editors receive the original editing request. Methods that require source and target text conditions use a description of the source fundus image and a target description that conveys the original editing intent. The references cited in this supplement are drawn from the main paper.

\paragraph{Qwen-Image-Edit base editor.}
The base editor~\cite{wu2025qwen} edits the input fundus photograph directly according to the original instruction. Its outputs show the lesions it generates and the drift outside the intended edit, providing a reference for measuring the effect of source reuse.

\paragraph{FlowEdit.}
FlowEdit~\cite{kulikov2025flowedit} uses the velocity fields associated with the source and target descriptions to construct an editing trajectory directly from the source fundus photograph to the target image. It provides the base comparison for lesion addition on FLUX.1-dev~\cite{blackforestlabs2024flux1dev}. As described in Sec.~3.6 of the main paper, RetainEdit on FLUX corrects only the target-branch velocity in this process and preserves the source branch and the host's update rules.

\paragraph{FreqEdit.}
FreqEdit~\cite{liao2026freqedit} extracts high-frequency components from reference velocity fields and injects them into the current editing velocity with spatially varying strength. For single-round lesion addition, the input fundus photograph supplies the reference information, and injection occurs along the denoising trajectory. Small retinal vessels, lesion boundaries, and fine textures can all contain substantial high-frequency content. This baseline tests how well source high-frequency guidance preserves these fine-scale details while allowing the requested lesions to be generated.

\paragraph{SpotEdit.}
SpotEdit~\cite{qin2026spotedit} identifies stable regions in a prediction based on perceptual similarity. SpotSelector determines where conditional image features can be reused, and SpotFusion dynamically fuses them with the editing features being updated. The source fundus photograph provides a spatial reference for preservation, and the original request drives lesion addition. This baseline tests how much spatial selection and fusion of source features can reduce unintended changes during local editing.

\paragraph{Stable Flow.}
The original Stable Flow method~\cite{avrahami2025stableflow} first inverts the source image and shares the attention keys and values of source image tokens only at selected Transformer layers during editing. These layers are selected by measuring how much the generated content changes when each layer is bypassed. The Qwen experimental design calls for probing the layers of that model again and reusing source image token keys and values at the selected layers. Target queries and text conditions remain in use for editing. This baseline tests whether layer-specific source feature sharing helps preserve vessel layout and background structure.

\paragraph{FreeFlux.}
FreeFlux~\cite{wei2025freeflux} uses rotary position embedding (RoPE) probes to distinguish attention layers that are more sensitive to position from those that are more sensitive to content. For lesion addition, we use its object addition branch and treat the requested lesion as the object to localize. The method first estimates its likely location, then shares source attention information in position-sensitive layers while leaving room to generate the new object. Comparing this baseline with layer sharing based on layer influence alone tests how lesion location cues in attention control affect preservation of surrounding content.

\paragraph{VAE-LFA.}
VAE-LFA~\cite{wang2026vaelfa} uses a low-pass operator to extract the latent's low-frequency component, aligns its statistics with a reference, and adds back the high-frequency residual of the edited latent. The original method uses statistics from earlier editing rounds as its reference. For single-round fundus editing, we use the source fundus latent as the reference and perform one low-frequency alignment on the final edited latent before decoding. This baseline tests how much aligning only the overall low-frequency statistics can reduce drift in background appearance.

\paragraph{SliderEdit.}
SliderEdit~\cite{zarei2026slideredit} learns a low-rank adapter that suppresses the effect of a target instruction and varies the instruction strength by scaling the adapter. Here, the complete lesion addition request is treated as one unit of control. The preservation condition serves as the reference for suppressing the edit, allowing the strength of the full request to be adjusted. This baseline tests how source preservation and target lesion generation change together as the editing drive is reduced.

\section{Protected-Region Evaluation and Manual Review}

\subsection{Evaluation Regions and Boundary Support}

\paragraph{Definition of the protected region.}
As described in Sec.~4.1 of the main paper, protected-region evaluation excludes locations where editing is allowed and locations marked as uncertain. Let $\Omega$ be the initial pixel domain for evaluation, $A_{\rm allow}$ the allowed edit region, and $U_{\rm eval}$ the uncertain region. The support for this evaluation is
\begin{equation}
 P_{\rm eval}=\Omega\setminus(A_{\rm allow}\cup U_{\rm eval}).
 \label{eq:protected}
\end{equation}
Field-of-view (FOV) evaluation computes the metrics over the entire valid fundus FOV, including locations where editing is allowed.

\paragraph{Evaluation mask for the matched Qwen comparison.}
For this paired evaluation, a segmenter uses the source image and the base editor output to identify reliable addition candidates. The uncertain region is constructed from lesion candidates obtained with looser criteria in the base output and the dataset reference. The candidate region is dilated, and the reliable addition region is then excluded. The remaining region within the valid field of view is the protected region. Section~3.5 of the main paper defines the regions and targets used for training supervision.

\paragraph{Handling boundaries.}
RGB MAE is computed over the RGB pixels in $P_{\rm eval}$. SSIM~\cite{wang2004ssim} uses local windows, LPIPS~\cite{zhang2018lpips} uses image patches, and the $H_1,H_2,L_2$ band errors are computed from two-level Haar coefficients~\cite{mallat1989wavelet}. A window, patch, or coefficient contributes to the protected-region metric only when all pixels in its support lie in $P_{\rm eval}$.

\paragraph{Band errors.}
For $b\in\{H_1,H_2,L_2\}$, let $\mathcal V_b$ denote the set of coefficients that meet the support requirement above. We apply a two-level Haar decomposition to the final RGB output $y$ and the source image $x$. The band error is the mean absolute difference between corresponding coefficients.
\begin{equation}
 E_b(y,x)=\frac{1}{\abs{\mathcal V_b}}
    \sum_{j\in\mathcal V_b}\abs{(\W y)_{b,j}-(\W x)_{b,j}}.
\end{equation}
\paragraph{Implementation of Qwen protected-region scoring.}
This comparison uses an $11\times11$ Gaussian SSIM window with a standard deviation of 1.5. AlexNet LPIPS first uses $128\times128$ patches with a stride of 64. If no patch meets the protected-region support requirement, it uses $64\times64$ patches with a stride of 32. Up to 16 eligible patches are selected deterministically per image. Full pixel support for the two-level Haar decomposition is checked over $2\times2$ pixels for $H_1$ and $4\times4$ pixels for $H_2$ and $L_2$.

\subsection{Manual Review of Edit Completion}

For each case, we inspected the RetainEdit output alongside the source fundus photograph, the original editing instruction, and the paired editing reference released by Med-Banana~\cite{chen2026medbanana}. We used the source photograph to identify newly added lesions. The reference illustrates one synthetic edit for the given instruction. We checked whether the output added lesions of the specified type. When the instruction specified a count, location, or extent, we checked those requirements as well. An edit was marked complete when it met all applicable requirements. Of the 200 test outputs, 190 met these requirements. Figure~\ref{fig:manual-review-examples} illustrates the visual comparison using four earlier editing examples.

\begin{columnpanel}
\includegraphics[width=.92\linewidth]{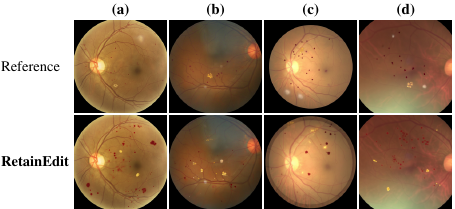}
\captionof{figure}{Four examples of retinal lesion addition.}
\label{fig:manual-review-examples}
\end{columnpanel}

\subsection{Original Editing Instructions for the Displayed Examples}

The following are the complete English instructions for the columns of Fig.~\ref{fig:manual-review-examples}.

\paragraph{(a) \texttt{303\_left}}
{\small\raggedright
Modify this normal fundus image to show subtle, early-stage non-proliferative diabetic retinopathy. All changes must be minimal and seamlessly blend with the original image's characteristics.\par
Strictly adhere to these rules:
\textbullet\ Preserve the original image's noise, grain, texture, brightness, and contrast.
\textbullet\ Do not alter the optic disc, macula, or major blood vessels.
\textbullet\ Leave all existing device artifacts, watermarks, or grid lines untouched.\par
Introduce only the following specific, medically plausible features:
1.  \textbf{Microaneurysms:} Add a few, very small, circular, deep-red dots directly on top of the smaller blood vessels, scattered in the posterior pole.
2.  \textbf{Hemorrhages:} Place several small, irregular, dot-and-blot shaped red splotches in the nerve fiber layer, near the affected vessels.
3.  \textbf{Hard Exudates:} Create one small, distinct cluster of waxy, yellowish-white deposits in an area near the other changes.
4.  \textbf{Cotton Wool Spots:} Add one or two faint, fluffy, whitish patches with soft, indistinct borders on the retinal surface.\par
}

\paragraph{(b) \texttt{364\_right}}
{\small\raggedright
Edit this normal fundus image to introduce realistic signs of moderate non-proliferative diabetic retinopathy, adhering strictly to the principle of minimal change.\par
Add the following subtle and medically plausible features:
\textbullet\ Several tiny, pin-point red dots (microaneurysms) and a few small, irregular deep-red blotches (hemorrhages). Scatter these primarily in the posterior pole, near the smaller blood vessels.
\textbullet\ A small, localized cluster of bright yellow, waxy-looking deposits (hard exudates) near the macular area.
\textbullet\ One or two small, fluffy, pale-white patches with soft, indistinct borders (cotton wool spots) on the surface of the retina.\par
CRITICAL FIDELITY RULES:
\textbullet\ All additions must be seamlessly integrated \emph{within} the retinal layers, not appearing overlaid.
\textbullet\ Perfectly match the color saturation, brightness, contrast, and noise/grain texture of the original photograph.
\textbullet\ The fundamental anatomy (optic disc, fovea, major blood vessels) and the background retinal texture must remain completely unchanged.
\textbullet\ Preserve all original device artifacts, watermarks, grid lines, and overall imaging characteristics.
\textbullet\ Ensure every added feature is unique in shape and size with soft, natural-looking edges.\par
}

\paragraph{(c) \texttt{3382\_left}}
{\small\raggedright
Modify this normal fundus image to show early-to-moderate non-proliferative diabetic retinopathy.\par
Introduce the following features, ensuring they are subtle and look completely natural:\par
1.  \textbf{Tiny Red Dots:} Scatter 8-12 very small, distinct, circular deep-red dots along the smaller blood vessels.
2.  \textbf{Small Red Blotches:} Add 4-6 small, irregular, dark red blotches within the retinal layer, near the vessels.
3.  \textbf{Waxy Yellow Deposits:} Place a small cluster of tiny, bright, yellowish specks with well-defined edges.
4.  \textbf{Fluffy White Patches:} Add 1-2 small, faint, whitish patches with soft, indistinct borders.\par
CRITICAL INSTRUCTIONS:
\textbullet\ All additions must seamlessly blend with the original image's texture, lighting, and focus.
\textbullet\ Do NOT alter the optic disc, macula, or the path of the main blood vessels.
\textbullet\ Preserve the original noise, grain, contrast, brightness, and sharpness.
\textbullet\ Do NOT modify any device artifacts, watermarks, or existing annotations.
\textbullet\ The changes must be minimal, only introducing the features described above while leaving all other areas of the image completely untouched.
\textbullet\ Ensure no added features have sharp digital edges or appear as duplicated patterns.\par
}

\paragraph{(d) \texttt{3065\_right}}
{\small\raggedright
Edit this normal fundus photograph to introduce signs of early-to-moderate diabetic retinopathy.\par
\textbf{Add the following features subtly and realistically:}
1.  \textbf{Tiny Red Spots:} Scatter 10-15 tiny, deep-red circular dots (microaneurysms) and a few slightly larger, irregular red blotches (hemorrhages) across the central retina, some near the smaller blood vessels.
2.  \textbf{Yellow Deposits:} Add one or two small, irregular clusters of waxy, yellowish deposits (hard exudates) with soft, well-integrated edges.
3.  \textbf{White Patches:} Place one or two small, fluffy, pale-white patches (cotton-wool spots) on the surface of the retina.\par
\textbf{Strictly adhere to these rules:}
\textbullet\ All added features must vary in size and shape, appearing random and natural, not copied or patterned.
\textbullet\ The changes must be minimal. All original anatomical structures\textemdash{}including the optic disc, macula, major blood vessels, and retinal background\textemdash{}must remain completely unchanged.
\textbullet\ Perfectly preserve the original image's brightness, contrast, sharpness, noise, and grain texture.
\textbullet\ Do NOT alter any existing device artifacts, watermarks, or grid lines.
\textbullet\ Ensure no sharp digital edges, unnatural blending, or obvious signs of manipulation.
\textbullet\ Do NOT add any text, labels, or signs of other diseases.\par
}

\section{Sampling and Correction Magnitude}
\label{sec:inference}

\subsection{Step-by-Step Sampling}

Qwen generates an output in 50 steps using its native editing pipeline. As in Sec.~3.1 of the main paper, $i$ is zero-based. The reinjection indices are $\mathcal I=\{15,\ldots,29\}$, and the weight refresh indices are $\mathcal R=\{15,20,25\}$, corresponding to steps 16--30 and steps 16, 21, and 26, respectively. The per-band reinjection weight is capped at $\alpha_{\max}=0.75$. Between refreshes, the latest weight maps correct the editing prediction at the current step.

\begin{columnpanel}
\captionof{table}{Qwen sampling pseudocode.}
\label{tab:algorithm}
\small
\setlength{\tabcolsep}{4pt}
\renewcommand{\arraystretch}{1.13}
\begin{tabular}{@{}r >{\raggedright\arraybackslash}p{\dimexpr\linewidth-20pt\relax}@{}}
\toprule
 & \textbf{Inputs} Source image $x$, request $p$, preservation conditions $p_K,p_{K'}$, frozen LS and full controller, reinjection steps $\mathcal I$, and refresh steps $\mathcal R$.\\
\midrule
1 & Encode $\vv z_x\gets E(x)$, compute source coefficients $C_x\gets\W(\vv z_x)$, and initialize the sampling state.\\
2 & \step{for} sampling step $i$ \step{do}\\
3 & \quad Using $p$, compute the current guided velocity $\vv v_i^p$ and set $\vv v_{\rm use}\gets\vv v_i^p$.\\
4 & \quad \step{if} $i\in\mathcal I$, compute $\hat{\vv z}_i^p=\vv z_i-\sigma_i\vv v_i^p$.\\
5 & \qquad \step{if} $i\in\mathcal R$, predict the clean latent under each preservation instruction at the same state and with the same image condition.\\
6 & \qquad Construct $\bar{\vv F}_i$ from the predictions for the three conditions. Predict the band weights, match their per-band means to frozen LS using Eq.~(5) of the main paper, and store them as $\{\alpha_b\}$. \step{end if}\\
7 & \qquad Compute the current editing coefficients $C_{i,b,k}=\W(\hat{\vv z}_i^p)_{b,k}$ and reinject the source using
$\tilde C_{i,b,k}=C_{i,b,k}+\alpha_b\odot(C_{x,b,k}-C_{i,b,k})$.\\
8 & \qquad Apply the inverse transform $\tilde{\vv z}_i=\W^{-1}(\tilde C_i)$ and set $\vv v_{\rm use}\gets(\vv z_i-\tilde{\vv z}_i)/\sigma_i$. \step{end if}\\
9 & \quad Advance the Qwen native scheduler using $\vv v_{\rm use}$. \step{end for}\\
10 & Decode the final latent with $D$.\\
\bottomrule
\end{tabular}
\end{columnpanel}

Steps 5--6 use $\hat{\vv z}_i^q=\vv z_i-\sigma_i\vv v_i^q$ to obtain a clean prediction from each conditional velocity. We then compute the editing response $\hat{\vv z}_i^p-\hat{\vv z}_i^{p_K}$, the preservation offset $\hat{\vv z}_i^{p_K}-\vv z_x$, and the wording difference $\hat{\vv z}_i^{p_{K'}}-\hat{\vv z}_i^{p_K}$. We align and concatenate the three contrasts, their band magnitudes, the source latent, and the noise level, then standardize the features channel-wise to obtain $\bar{\vv F}_i$.

\subsection{Correction Magnitude under Equal Mean Weights}

The correction at each location is the product of its reinjection weight and the difference between the source and current editing coefficients. Even when the mean weight is fixed, placing larger weights at locations with larger source-to-prediction differences produces a larger correction.

\paragraph{Two-location example.}
Suppose the differences from the source coefficients at two locations in the same band are 4 and 1. The weight assignments $(0.5,0)$ and $(0,0.5)$ both have mean 0.25, but give corrections of $(2,0)$ and $(0,0.5)$, respectively. The root mean square (RMS) of the first correction is four times that of the second.

Fix the editing prediction at the same state and write $\Delta C_{b,k}=C_{x,b,k}-C_{i,b,k}$. By orthonormality of the two-level Haar transform, the mean squared magnitude of the latent correction equals that of the coefficient correction.
\begin{equation}
\begin{split}
 \frac{\|\tilde{\vv z}_i-\hat{\vv z}_i^p\|_2^2}{N}
 &=\frac{1}{N}\sum_{b}\sum_{k\in K_b}\sum_{u,c}
 \\[-2pt]
 &\quad \alpha_b(u)^2\abs{\Delta C_{b,k}(u,c)}^2 .
\end{split}
\label{eq:rms}
\end{equation}
Here, $N$ is the number of scalar entries in the latent, $u$ and $c$ index spatial locations and channels, and $K_b$ is the set of subbands in band $b$. The square root of Eq.~\eqref{eq:rms} is the RMS of the correction.

Table~3 in Sec.~4.4 of the main paper compares continuous, hard-support, and spatially uniform allocation on cached states with fixed clean latent predictions. The comparisons separately match the per-band mean weights and the RMS of the actual correction. The per-band mean measures the average source reuse weight within a band. The RMS measures the magnitude of the actual latent correction.

\section{Cross-Dataset Transfer and Quantitative PIE-Bench Results}
\label{sec:piebench}

\paragraph{Frozen transfer.}
Section~4.2 of the main paper reports transfer to 27 fundus images from IDRiD~\cite{porwal2018idrid} and 50 natural images from PIE-Bench~\cite{ju2024pnpinversion}, with both the generative model and the fundus-trained controller frozen. IDRiD changes the source of the fundus images, while PIE-Bench changes both the image domain and the editing task. All six preservation metrics improve over the base editor on both datasets, with LPIPS reductions of 20.73\% and 28.47\%, respectively. Figure~4 in the main paper shows one editing example from each dataset, and Fig.~5 summarizes MAE, LPIPS, and $L_2$.

\paragraph{Paired setup.}
The PIE-Bench evaluation uses the 50 natural-image tasks reported in the main paper. For each task, the two methods use the same source image, editing request, and initial noise.

\begin{columnpanel}
\captionof{table}{Protected-region metrics on PIE-Bench.}
\label{tab:piebench-overall}
\small
\setlength{\tabcolsep}{2.0pt}
\begin{tabular*}{\linewidth}{@{\extracolsep{\fill}}lrrrrrr@{}}
\toprule
Method & MAE$\downarrow$ & SSIM$\uparrow$ & LPIPS$\downarrow$ & $H_1$$\downarrow$ & $H_2$$\downarrow$ & $L_2$$\downarrow$\\
\midrule
Qwen & 0.1414 & 0.5290 & 0.4579 & 0.0192 & 0.0515 & 0.5417\\
RetainEdit & \textbf{0.0923} & \textbf{0.6123} & \textbf{0.3275} & \textbf{0.0159} & \textbf{0.0458} & \textbf{0.3447}\\
\bottomrule
\end{tabular*}
\end{columnpanel}

\paragraph{Per-image and per-task results.}
RetainEdit reduces MAE, LPIPS, and $L_2$ and improves SSIM on all 50 images. It reduces $H_1$ and $H_2$ on 47 images each. Mean MAE, LPIPS, and $L_2$ decrease in all seven edit categories. For example, LPIPS decreases by 23.14\% for addition and 25.18\% for removal.

\begin{columnpanel}
\captionof{table}{Percentage reduction in mean error by edit category.}
\label{tab:piebench-categories}
\small
\begin{tabular*}{\linewidth}{@{\extracolsep{\fill}}lrrrr@{}}
\toprule
Edit category & Samples & MAE & LPIPS & $L_2$\\
\midrule
Object replacement & 10 & 37.92 & 26.78 & 39.22\\
Object addition & 10 & 27.71 & 23.14 & 29.31\\
Object removal & 10 & 27.82 & 25.18 & 29.95\\
Content modification &  5 & 44.46 & 40.70 & 46.01\\
Pose modification &  5 & 31.49 & 26.29 & 32.29\\
Color modification &  5 & 41.89 & 40.25 & 43.31\\
Material modification &  5 & 36.08 & 23.78 & 37.91\\
\bottomrule
\end{tabular*}
\end{columnpanel}

\section{Ablation Setup}

\paragraph{Evaluation and pairing.}
Table~1 of the main paper reports the main experimental results. To provide matched references for the ablation variants, we reevaluated the Base editor and RetainEdit (Full) in the evaluation batch used for Table~2. For each source image, the variants and the full model used the same editing instruction, initial noise, and sampling settings. We computed MAE, SSIM, and LPIPS over the same evaluation region. The Base and Full values in Table~2 come from this ablation evaluation.

\paragraph{Ablation variants.}
\textit{w/o LF reuse} disables source coefficient reinjection in $L_2$ while retaining reinjection in $H_1$ and $H_2$. \textit{Spatial mixing} uses a single spatial weight map to mix the source latent and editing prediction directly, replacing band-specific reinjection in the wavelet domain. \textit{w/o wording difference} masks the difference between the predictions under the two preservation instructions and the band-magnitude features of that difference. Each variant is compared with the Full model from the same batch.

\paragraph{Cached-state comparison.}
We also compared full-band reuse with high-frequency-only reuse on matched cached states from 32 images and three training seeds. Full-band reuse reduced the protected-region latent MSE by 79.08\% while improving added-region weak-target agreement.

\end{document}